\documentclass[10pt,twocolumn,letterpaper]{article}

\usepackage{wacv}              

\usepackage{makecell}

\usepackage{tcolorbox}

\definecolor{wacvblue}{rgb}{0.21,0.49,0.74}
\usepackage[pagebackref,breaklinks,colorlinks,allcolors=wacvblue]{hyperref}

\def\wacvPaperID{*****} 
\def\confName{WACV}
\def\confYear{2027}

\title{Zero-Shot Document Image Quality Assessment from a \\Vision-Language Model's Internal States}

\author{Gwang Gook Lee, Jay Mohta, Kenan Emir Ak, Yan Xu, and Dimitrios Dimitriadis \\
Amazon\\
Seattle, WA, USA\\
{\tt\ \{gglee, jaymoht, kenanea, yanxuml, dbdim\}@amazon.com}
}

\begin{document}
\maketitle
\begin{abstract}
Document Image Quality Assessment (DIQA) estimates how readable a captured document page is. Existing methods score the image itself, with handcrafted features from the pixels, a quality regressor trained on labels, or a vision-language model (VLM) prompted to rate the image. Instead of scoring the image, we ask the model to \textbf{read} the page and judge the reliability of that transcription from the model's own internal signals as it generates it. We hypothesize that a VLM asked simply to transcribe a page already encodes how readable that page is. One normal transcription pass yields per-token output confidence, image-attention, and layer-wise signals, each reduced to one score per image, with no quality head trained, no labels at inference, and no rating prompted. We evaluate on SmartDoc-QA, choosing every configuration on a small labeled development split and building the readability label from three current open-weight readers. Pooling all test images, the model's output confidence over its first 128 generated tokens reaches a Spearman correlation of 0.77, above the same model's prompted quality rating (0.45) and close to a frontier model's rating (0.73). An equal-weight average of four internal signals reaches 0.86. Across six open models, output confidence is the most stable signal (0.65 to 0.81). We also find that the OCR-accuracy label shipped with the benchmark was produced by OCR engines run when it was released in 2015, and every zero-shot method, ours and prompted ratings alike, scores low against it (SRCC 0.23 to 0.46). Current readers recover more than half of the text on pages the shipped label scores zero, so we re-ground the label on current readers.
\end{abstract}
    
\section{Introduction}

A document image is only as useful as the text that can be recovered from it.
Blur, poor lighting, perspective, and compound degradations routinely push
camera-captured documents below the point where their text can no longer be
recovered. Document Image Quality Assessment (DIQA) aims to judge whether an image
is readable. It predicts a readability score from the captured image, where
``quality'' means readability rather than aesthetics.

Prior DIQA methods take one of two broad approaches. The first \emph{learns} the
quality predictor from data. The classic line engineers sharpness, gradient, focus, and
edge statistics and fits a regressor on top~\cite{frontiers2026}. The modern line, which
most current work follows, trains a deep model end to end to regress quality from pixels
against human mean-opinion-scores or OCR accuracy (for example the document-specific
regressor DocIQ~\cite{dociq2025}). Both fit to labels, so both need labeled quality data
and yield a predictor tied to its training distribution. Training-free metrics also
exist, such as the character-gradient score CG-DIQA~\cite{cgdiqa2018}. The second
approach needs no training and \emph{prompts a VLM to rate the image}~\cite{qdoc2025}. This
needs no labels, but it returns one of 3 to 5 verbalized levels~\cite{qalign2024}, a
coarse ordinal output~\cite{deqascore2025,centraltendency2026}. Such ratings correlate
only weakly with document readability~\cite{qdoc2025}.

Both approaches rely on an \emph{external output}, either a separately trained predictor's
score or the model's own verbalized rating. We instead read the model's
\emph{internal states}, and we reframe what DIQA asks. The question becomes how reliably
the model can \emph{read} the image. Quality, in this
view, is the reliability of the read. We hypothesize that a VLM's internal states, as it
reads a page, reflect how readable that page is. On a clean page the model resolves each character
decisively. On a degraded page it is less decisive where the text is hard to see, and
this can show up in the output distribution, in the attention to the image, and in what
intermediate layers predict.

Reading a model's own states to judge the reliability of its output is an established
idea. Hidden activations, attention, output uncertainty, and the logit lens have been used
to flag untrustworthy answers and object
hallucinations~\cite{lrp2025,svar2025,sep2024,jiang2024interp}. That work targets
question answering, grounding, and scene-text correctness, not a document quality score.
We bring these established signals to a new target, document readability. We run one
transcription pass, read the internal signals as the model generates, and reduce each to
one score per image. The selected output-confidence score needs only the first 128
generated tokens, so a full page-length transcription is not required. This route avoids
both drawbacks at once. It trains no quality head, uses no labels at inference, and needs
no rating prompt, and it gives a continuous score rather than a 3 to 5 level label, so a user can choose an operating point on a continuous score
instead of a handful of fixed buckets.

We evaluate this approach on SmartDoc-QA~\cite{smartdocqa2015}. We pool all test images, as the
benchmark and the prompted-rating baseline do, and choose every configuration on a small
development split of documents, separate from the test documents. Output confidence reaches a Spearman correlation (how well
the signal orders images by readability) of 0.77, above the same model's prompted quality
rating (0.45) and close to a much larger frontier model's rating (0.73). With the model held fixed, reading the page gives a better readability
estimate than asking for a rating (Table~\ref{tab:prompt-control} isolates the effect of the
task). An equal-weight average of four signals reaches 0.86. Across six open models, output confidence is the
most stable signal (0.65 to 0.81).

Our evaluation also shows that the OCR-accuracy label shipped with the benchmark was
produced by two OCR engines run when the benchmark was released in 2015, FineReader and
Tesseract, that modern readers now outperform. On the 21\% of pages that the shipped label scores zero, current readers
recover a median of 57 to 73\% of the characters. The label must be re-grounded on current
readers for the evaluation to be valid (\S\ref{sec:stale}). We build it from three
open-weight readers chosen by their accuracy on clean captures, taking the per-image median
so that a single reader's failure does not move the label. Other static OCR-accuracy
benchmarks are likely to need this correction as models improve, and the concurrent
study of Krithika et al.~\cite{frontiers2026} already relabels SmartDoc-QA with modern OCR engines.

In summary, we reframe document image quality as the reliability of a model's read, and we
measure it from the internal signals of a VLM during one transcription pass, with no quality
head, no labels at inference and no rating prompt. Output confidence over the first 128
generated tokens agrees with page readability at a Spearman correlation of 0.77, against 0.45
for the same model's prompted rating, and averaging four signals reaches 0.86. We also show
that the OCR-accuracy label shipped with SmartDoc-QA is stale, and we replace it with a
multi-reader label from current open-weight readers.

\section{Related Work}

\subsection{Training a document quality predictor}

Document image quality assessment (DIQA) predicts how usable a document image is.
We work in the no-reference setting (no clean version of the page is available), as
is standard for the camera-capture scenario and the benchmarks we use. The dominant
family \emph{learns} the predictor from labeled data. Early methods engineer image
features, either as training-free metrics (CG-DIQA~\cite{cgdiqa2018} uses
character-gradient sharpness) or with a shallow regressor on top (the concurrent
study of Krithika et al.~\cite{frontiers2026} predicts OCR accuracy from focus and edge features
with a random forest). The field then moved to deep models
trained end to end, which learn both the features and the score from pixels.
Q-Align~\cite{qalign2024} is trained on discrete text-defined levels aligned to human
mean-opinion-scores and scores by their probability-weighted average.
DeQA-Score~\cite{deqascore2025} and Q-SiT~\cite{qsit2025} refine this with a
score-distribution objective and joint scoring and quality description.
DocIQ~\cite{dociq2025} is a document-specific regressor trained on SmartDoc-QA's
OCR-accuracy label. Li et al.~\cite{li2019textline} train a text-line quality predictor on
synthetic text-line images. A broad survey is given by Alaei
et al.~\cite{alaei2023survey}.

Across both eras, training is the recurring cost. These methods need labeled quality
data, and the resulting predictor inherits the distribution and the reader that defined
its labels. When that reader is a frozen OCR engine, the label itself ages as models
improve. Krithika et al.~\cite{frontiers2026} already relabel quality by the
accuracy of \emph{modern} OCR engines, which supports our point that the engine defining
the label matters (\S\ref{sec:stale}). We use no handcrafted features, train nothing,
and prompt for no rating.

\subsection{Prompting a VLM to rate}

A training-free alternative prompts a vision-language model to rate the image
directly~\cite{qdoc2025}. This needs no labels, but it returns one of 3 to 5 verbalized
levels, a coarse ordinal output. Discretizing scores into levels loses information about the
score distribution~\cite{deqascore2025}, and multimodal raters compress predictions toward
the middle in clinical ordinal scoring~\cite{centraltendency2026}.
Q-Doc~\cite{qdoc2025} grounds such a rating against SmartDoc-QA's OCR-accuracy label,
making it the one prior prompted-rating method that shares our dataset and metric and
differs in mechanism; we compare most directly against it and run its exact prompt on
our own model.

\subsection{Reliability from model internal states}

A separate line asks whether a model's output can be
trusted, read from the model's own internal states. These methods fall into three groups.
\emph{Internal-state probes} read hidden activations and attention: Latent
Representation Probing~\cite{lrp2025} trains lightweight probes to detect reading
errors and abstain, after finding output probabilities miscalibrated for abstention on
scene-text questions. Attention-based detectors (SVAR~\cite{svar2025}),
contextual-embedding detectors (ContextualLens~\cite{contextuallens2024}) and
semantic-entropy probes~\cite{sep2024} likewise show that internal states carry a
truthfulness signal. Closest in mechanism to our logit-lens readout, Jiang et
al.~\cite{jiang2024interp} apply the logit lens~\cite{logitlens2020} to a VLM's internal
image representations. They find higher vocabulary probabilities for real objects than for
hallucinated ones, and they use that gap to detect and erase object hallucinations. The
logit lens on VLM states already carries a trustworthiness signal, but it was read for
object presence in a captioning or grounding task, not for document readability.

\emph{Output-distribution}
methods read reliability from the generated distribution instead: Consensus
Entropy~\cite{consensusentropy2026} measures agreement across models and
VL-Uncertainty~\cite{vluncertainty2024} across semantically equivalent perturbed prompts. A \emph{token-level
uncertainty map}, closest to our per-token view, scans per-token entropy with a sliding window to
flag likely OCR errors~\cite{slidingwindow2025}. This line
reads internal signals to judge whether an \emph{output} can be trusted; we read the
same kind of signal for a different target, whether the \emph{input} can be read at
all. Across language and vision-language models it has so far targeted question
answering, object hallucination, and scene-text correctness, not a document quality
score. Unlike abstention on single answers, we rank whole pages by readability, which needs
no calibrated probabilities and trains no probe.

\subsection{Our position}
\label{sec:position}

The field treats the quality label as a fixed property of the image; we argue it is
model-relative. A trained predictor inherits whatever reader defined its labels, and
in the reading benchmarks we use that reader is a frozen OCR engine. A modern
VLM reads pages that engine could not (\S\ref{sec:stale}), so its accuracy label no
longer measures readability for the model under test. We re-ground
readability on three current open-weight readers. On that re-grounded label we compare the
internal signal with a prompted rating on the same model, so that the model is held fixed.

\section{Method}

\subsection{Reading probe}
\label{sec:probe}

\begin{figure}[ht]
  \centering
  \includegraphics[width=\linewidth]{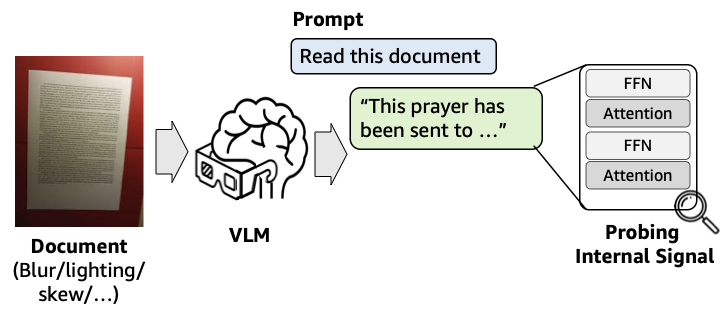}
  \caption{Overview of the approach: a VLM reads a degraded page while we probe its
  internal states. The prompt is shortened here; the full reading prompt is given above.}
  \label{fig:overview}
\end{figure}

Figure~\ref{fig:overview} shows the approach: a reading pass over the image and a
probe of the model's internal states as it reads. We then aggregate those signals
to one score per image (\S\ref{sec:aggregation}). Given a document image, we run a single whole-page transcription with an
open VLM, using a plain reading instruction:
\begin{tcolorbox}[colback=gray!5, colframe=gray!50, boxrule=0.5pt, left=4pt, right=4pt, top=2pt, bottom=2pt]
\small\textbf{Reading prompt:} ``Transcribe all the text in this image exactly as
written, preserving reading order.''
\end{tcolorbox}
We deliberately avoid any quality-related
wording, so the model is asked to read, not to judge.

\subsection{Internal signals}
\label{sec:signals}

While the model generates the transcription, we capture three families of signals
per generated token $t$. Let $z_t$ be the output logits, $p_t =
\mathrm{softmax}(z_t)$ the next-token distribution, and $y_t$ the emitted
(greedy) token. Let $h_t^{(\ell)}$ be the hidden state at layer $\ell$ (final
layer $L$) at the position that produces $y_t$, and $W_U$ the unembedding (output)
matrix. Every per-token signal below refers to the same step, the distribution
the model emits $y_t$ from.

\paragraph{Output confidence.} Output confidence measures how peaked the next-token
distribution is. We read it two ways, the predictive \emph{entropy} and the
probability of the output token $y_t$ (the greedily emitted token), which we call
the \emph{output token probability}:
\begin{align}
  H_t &= -\sum_v p_t(v)\log p_t(v), \\
  g_t &= p_t(y_t).
\end{align}
High entropy, or low $g_t$, means the model is unsure which token to
emit~\cite{malinin2021structured}.

\paragraph{Image-attention.} Image-attention measures how much of the model's
attention falls on the page as it reads. We expect a model that can see the text to look
at the image tokens while it copies the text, and a model that cannot to rely more on its
language prior. At an attention layer $\ell$ the weights
over all keys sum to one, so
summing them over the image-token subset gives the \emph{fraction} of attention
mass placed on the image,
\begin{equation}
  a_t^{(\ell)} = \sum_{j \in \mathrm{img}} \alpha_{t,j}^{(\ell)} \in [0,1],
\end{equation}
where $\alpha_{t,j}^{(\ell)}$ is the attention weight from the position that produces $y_t$ to key $j$ at
layer $\ell$, averaged over heads. Prior work reads attention to the image as evidence of
grounding~\cite{svar2025}.

\paragraph{Layer-wise signals.} The three layer-wise signals decode the model's intermediate
hidden states into vocabulary distributions and read a scalar off them. All three apply the final layer-norm and the unembedding matrix to the hidden state
at layer $\ell$, the logit lens~\cite{logitlens2020},
\begin{equation}
  q_t^{(\ell)} = \mathrm{softmax}\!\big(W_U\, \mathrm{LN}_f(h_t^{(\ell)})\big),
\end{equation}
and differ in what scalar they read off the resulting per-layer distributions
$\{q_t^{(\ell)}\}_{\ell \in \mathcal{P}}$ over the probed layers $\mathcal{P}$, a fixed subset of the model's layers (listed in
\S\ref{sec:aggregation}).

\begin{itemize}
\item \textbf{Logit-lens readout}: the log-probability the
  lens at layer $\ell$ assigns to the output token $y_t$,
  \begin{equation}
    R_t^{(\ell)} = \log q_t^{(\ell)}(y_t),
  \end{equation}
  measuring how early, and how confidently, the representation commits to the token
  it will output.

\item \textbf{DoLa margin}~\cite{chuang2024dola}: the later layers of a transformer refine what
  the earlier layers propose. A large gap between the final-layer confidence in
  the output token and the earlier layers' confidence signals that the answer was
  decided late, under correction. We measure the gap as the margin on the
  output token between the final layer and the probed premature layers, a variant of DoLa's
  quantity for amplifying mature-layer evidence,
  \begin{equation}
    D_t = \log q_t^{(L)}(y_t) - \frac{1}{|\mathcal{P}_{<L}|}\sum_{\ell \in \mathcal{P}_{<L}} \log q_t^{(\ell)}(y_t).
  \end{equation}
  This is a static-layer form of DoLa's contrast, used only as a detector, without DoLa's
  dynamic per-token layer selection or its contrastive decoding.

\item \textbf{Overthinking signal}~\cite{overthinking2026}: a model that reads
  cleanly settles on the same token early and holds it across layers, whereas a
  model struggling with a degraded page keeps changing its mind as the signal
  propagates. The score captures this as cross-layer prediction instability scaled
  by per-layer uncertainty, the fraction of \emph{distinct} top-1 tokens across the
  probed layers times the mean per-layer entropy,
  \begin{equation}
    S^{\mathrm{OT}}_t = \frac{\big|\{\arg\max_v q_t^{(\ell)}(v) : \ell \in \mathcal{P}\}\big|}{|\mathcal{P}|}
    \;\cdot\; \frac{1}{|\mathcal{P}|}\sum_{\ell \in \mathcal{P}} H\!\big(q_t^{(\ell)}\big),
  \end{equation}
  where $H(\cdot)$ is the Shannon entropy.
\end{itemize}

\subsection{Aggregation to a per-image quality score}
\label{sec:aggregation}

A whole-page read emits hundreds of tokens, so we reduce each per-token signal to one
number per image. We summarize output confidence by its \emph{low-confidence tail}, the
25th percentile of the output token probability $g_t$ (the 75th percentile of
the entropy $H_t$ gives nearly the same ranking at 128 tokens, Table~\ref{tab:budget}). The reason is that on a degraded page only a few tokens are genuinely
hard to read, and those are the low-confidence ones; a mean averages them away with the
many easy tokens, whereas a more extreme percentile (10th or 90th) rests on too few tokens
and is noisier. The DoLa margin and the overthinking signal are token means over the first 256 tokens. Image-attention
$a_t^{(\ell)}$ and the logit-lens readout $R_t^{(\ell)}$ are summarized per layer, and their
selected configurations use the token mean.

\paragraph{Configuration grid.} Each signal has free choices: the statistic that summarizes its
tokens, the layer it is read from, the number of tokens $N$ it uses, and its sign. We orient every
score so that higher means more readable. The sign records whether a higher raw value means a
more or a less readable page. It is fixed by definition for output confidence and unknown in
advance for the other signals, so we try both. The development Spearman correlation (SRCC)
selects one configuration per signal (\S\ref{sec:setup}).

For output confidence the grid is the entropy (mean, 75th and 90th percentile, maximum) or the
output token probability (mean, 25th and 10th percentile, minimum) over the first $N$ tokens,
with $N \in \{16, 32, 64, 128, 256\}$ or the full read. Image-attention uses layers 9, 18, 23 and
33, the mean, maximum, minimum, and 90th and 10th percentile, and the same $N$. The logit-lens readout uses
the token mean at layers 0, 9, 18, 23, 28, 33 and the final layer over 256 tokens, and at layer 9
for the other $N$. The DoLa margin and the overthinking signal have only the sign to select.
Table~\ref{tab:signals} lists the selected configurations.

\section{Experimental Setup}
\label{sec:setup}

\paragraph{Dataset.} We use SmartDoc-QA~\cite{smartdocqa2015}, which provides
4{,}260 smartphone-captured images of 30 documents (10 each of modern pages, letters and
receipts), each photographed 142 times under controlled lighting, motion and defocus blur,
and perspective, singly and in combination. Each image ships with a human ground-truth
transcription and per-image OCR accuracies from two OCR engines, FineReader and Tesseract~\cite{smartdocqa2015}.

\paragraph{Readability label.} We define a page's readability as the character accuracy
that current readers achieve on it. The benchmark ships an OCR-accuracy label, which we call the shipped label, but we
find it stale and re-ground readability on modern open-weight readers that are all separate
from the probed VLM, so predictor and label come from different systems reading the same
page. We motivate this and give the exact construction in \S\ref{sec:stale}, and keep the
shipped label for the comparison there.

\paragraph{Character accuracy.} A reader's \emph{character accuracy} measures how close
its output is to the ground-truth text: (characters $-$ errors) / characters, where the
errors are the character insertions, deletions and substitutions that turn the output into
the ground truth. We compute it with
ocreval~\cite{santos2019ocreval}, an open-source port of the UNLV-ISRI accuracy
tool~\cite{nartker2005isri}, which produced the dataset's shipped accuracy reports, so every
reader, old and new, is measured by the same program. The raw
score can go negative when a reader over-generates, which is why we clamp it for the
label.

\paragraph{Task and protocol.} The model runs one task unchanged, a whole-page
transcription of the image (\S\ref{sec:probe}). While it reads, we record its internal
signals and reduce each to one score per image (\S\ref{sec:aggregation}). To keep
configuration choice separate from evaluation, we split the 30 documents into 6
development documents (two of each type) and 24 test documents, so no page appears in
both. Every configuration and sign is chosen on the 852 images of the development documents and
frozen; all reported numbers come from the 3{,}408 test images. We repeat the choice with 9
and 12 development documents (nested, same seed) to check that it is stable. Output
confidence and image-attention select the same configuration each time, and the logit-lens readout
changes layer at 9 documents.

\paragraph{Metrics.} We measure how well a score ranks images by readability with the
Spearman rank correlation (SRCC), and report Pearson linear correlation (PLCC) as well.
We correlate the score with the label across all
3{,}408 test images, the setup of the benchmark and of the prompted-rating baseline. Confidence intervals (95\%) come
from 2{,}000 bootstrap resamples of test documents, because captures of one page are not
independent. We call one score above another only when their 95\% intervals do not
overlap; otherwise we compare point estimates. A coarse predictor such as a prompted five-level rating produces many ties,
which caps SRCC but affects PLCC less; we report both.

\paragraph{Model.} We run the probe on Qwen3-VL-4B-Instruct~\cite{qwen3vl2025}, an open 4B
vision-language model, and report our primary results on it; \S\ref{sec:crossmodel} repeats the protocol on
five further open models. The method needs white-box
access to hidden states and attention, so it requires an open model rather than a
closed API. Every signal is a raw model internal; no classifier is trained and no
quality label is used at inference.

\section{Results}

\subsection{The shipped OCR-accuracy label}
\label{sec:stale}

We first score every method against the OCR-accuracy labels that ship with SmartDoc-QA,
produced by FineReader and Tesseract. The shipped label is the mean of the two
character accuracies, each clamped to $[0,100]$ (Table~\ref{tab:stale}). Against it, every zero-shot
method is weak, and the prompted ratings reported by Q-Doc have higher point estimates than our internal signals.
The first four rows are our internal signals, which reach an SRCC of
only 0.23 to 0.44. The last two rows are prompted-rating correlations reported in the Q-Doc
paper~\cite{qdoc2025} for DeepSeek-VL2~\cite{deepseekvl2_2024},
also with Q-Doc's chain-of-thought (CoT) prompt (their best-reported configuration);
they are 0.45 and 0.46.

\begin{table}[h]
\centering
\resizebox{0.8\columnwidth}{!}{%
\begin{tabular}{lrr}
\toprule
Method & SRCC & PLCC \\
\midrule
Output confidence & 0.443 & 0.276 \\
Image-attention & 0.347 & 0.306 \\
Logit-lens readout & 0.352 & 0.328 \\
DoLa margin & 0.231 & 0.233 \\
\midrule
DeepSeek-VL2 (Q-Doc) & 0.447 & 0.371 \\
DeepSeek-VL2 + CoT (Q-Doc) & 0.460 & 0.389 \\
\bottomrule
\end{tabular}}
\caption{Methods scored against the shipped label. Our four signals, scored on the test images, use the Table~\ref{tab:signals} configurations. The last two rows
are borrowed from Q-Doc~\cite{qdoc2025}, which uses all 4{,}260 images and its own average of
the shipped accuracies.}
\label{tab:stale}
\end{table}

Predictors trained on the dataset's shipped OCR-accuracy
labels reach higher correlations (for example SRCC 0.75 for the text-line model of Li et al.~\cite{li2019textline}, trained
only on synthetic text lines and scored against the mean of the two engines; 0.85 for the
random-forest model of Krithika et al.~\cite{frontiers2026}; and
0.91 for DocIQ~\cite{dociq2025} on a cleaned subset of 2{,}130 images). A trained predictor inherits the reader that produced its labels
(\S\ref{sec:position}), so these values do not show that the label measures readability.
Table~\ref{tab:reader-gap} scores several
readers against the human ground-truth transcriptions of the same 4{,}260 images. The shipped
label has a median character accuracy of 5.6\% and is zero on 21\% of the images. PP-OCRv6~\cite{ppocrv6_2026},
LightOnOCR-2-1B~\cite{lightonocr2026} and MinerU2.5-Pro~\cite{mineru25pro2026} reach
medians of 88 to 92\% on these images. The gap is sharpest on the 910 pages the shipped label scores zero. On those pages current readers still recover a median of 57 to 73\% of the
characters, and 61 to 81\% of the pages at 50\% or better. An OCR-accuracy label ages with the
engine that produced it, and most pages that an old engine failed are pages current
readers can largely read. The shipped label is a poor target for a zero-shot method.

\begin{table}[h]
\centering
\resizebox{\columnwidth}{!}{%
\begin{tabular}{lrrrrr}
\toprule
 & & & & \multicolumn{2}{c}{Pages shipped label $= 0$} \\
\cmidrule(lr){5-6}
Reader & Median & Mean & \% $= 0$ & Median & \% $\ge 50$ \\
\midrule
Shipped label & 5.6 & 20.2 & 21.4 & 0.0 & 0.0 \\
PP-OCRv6 medium & 90.1 & 75.5 & 0.7 & 57.4 & 61.1 \\
LightOnOCR-2-1B & 91.6 & 79.6 & 4.9 & 73.2 & 80.8 \\
MinerU2.5-Pro & 88.2 & 75.0 & 7.1 & 61.1 & 62.7 \\
Re-grounded label & 91.1 & 77.9 & 2.8 & 64.6 & 67.8 \\
\bottomrule
\end{tabular}}
\caption{ISRI character accuracy against human ground truth on all 4{,}260 images. The last two
columns are computed only on the 910 pages where the shipped label is zero.}
\label{tab:reader-gap}
\end{table}

\paragraph{Re-grounding on current readers.} We rebuild the label from three current
open-weight readers. It is the per-image median character accuracy of PP-OCRv6~\cite{ppocrv6_2026}
(medium, with its optional pre-processing off and its own line order),
LightOnOCR-2-1B~\cite{lightonocr2026}, and MinerU2.5-Pro~\cite{mineru25pro2026}. Two
requirements guide the choice. First, the label must come from systems
other than the probed model, so the probed VLM is excluded. Second, a single reader's errors should not become the label, and the median of three
ignores any one reader's failure, which on 6.8\% of pages scores more than 30 points below
the other two (most often MinerU2.5-Pro), with the median following the other two. The
three readers were chosen by one rule fixed before any signal was scored, a character
accuracy above 90 on the 180 clean captures (no blur, no perspective, good light). Each
reader's accuracy is clamped to $[0,100]$, and VLM markup (HTML tables, markdown) is
stripped before the median.

\subsection{Internal signals on the re-grounded label}
\label{sec:regrounded}

With the label re-grounded, we test whether the internal signals reflect how readable a page is.
We first compare the signals, then check that they carry information beyond the read
length, and finally average them. Table~\ref{tab:signals} reports how well each signal agrees
with the label, at the configuration selected on the development documents.

\begin{table}[h]
\centering
\resizebox{\columnwidth}{!}{%
\begin{tabular}{lllrrrr}
\toprule
 & \multicolumn{3}{c}{Selected configuration} & Dev & \multicolumn{2}{c}{Test} \\
\cmidrule(lr){2-4}\cmidrule(lr){6-7}
Method & Aggregation & Layer & $N$ & SRCC & SRCC [95\% CI] & PLCC \\
\midrule
Output confidence & p25 prob. & -- & 128 & 0.938 & \textbf{0.775 [0.62, 0.86]} & 0.772 \\
Image-attention & mean & 33 & 64 & 0.862 & 0.733 [0.57, 0.80] & 0.516 \\
Logit-lens readout & mean & 9 & full & 0.854 & \underline{0.760} [0.62, 0.81] & 0.637 \\
DoLa margin & mean & final & 256 & 0.535 & 0.436 [0.08, 0.70] & 0.458 \\
Overthinking & mean & all & 256 & 0.772 & 0.591 [0.32, 0.75] & 0.600 \\
\midrule
Combination & mean of four & -- & -- & 0.897 & 0.857 [0.76, 0.89] & 0.791 \\
\bottomrule
\end{tabular}}
\caption{Selected configuration and ranking quality of each signal on the re-grounded label.
Configurations are chosen on the 6 development documents; SRCC [95\% CI] and PLCC are on the
24 test documents. Bold marks the best single signal and underline the second best. p25 prob. is
the 25th percentile of the token probability, and $N$ the number of tokens read. Image-attention,
the DoLa margin and overthinking are negated so that higher means more readable.}
\label{tab:signals}
\end{table}

\paragraph{Signal comparison.} Output confidence has the highest point estimate among the single signals. Its output token
probability over the first 128 generated tokens reaches an SRCC of 0.775 [0.62, 0.86],
against 0.443 on the shipped label (Table~\ref{tab:stale}).
Image-attention, the share of attention that falls on the image, reaches 0.733, and the
logit-lens readout~\cite{logitlens2020}, which reads the emitted token from an intermediate layer, reaches
0.760. Their 95\% intervals overlap, so we do not claim a difference among the three. The DoLa
margin~\cite{chuang2024dola} and the overthinking signal~\cite{overthinking2026} have lower point estimates (0.436 and 0.591), and the overthinking signal
varies widely across models (0.011 to 0.795, Table~\ref{tab:crossmodel}). For the logit-lens readout at 256 tokens, the
best layer on the development documents (33, SRCC 0.81) is not the best on the test documents
(layer 9, $+0.73$ against $+0.57$ for layer 33). We select layers on the development documents only,
and the joint choice of layer and read length is layer 9 with the full read (Table~\ref{tab:signals}).

\paragraph{Read length as a baseline.} Degraded pages produce shorter transcriptions, so the
read length (the number of tokens in the transcription) alone ranks the pages with an SRCC of 0.68
(Table~\ref{tab:lengthctl}). We check that each signal carries information beyond
this free baseline. For this we use a partial Spearman correlation, which measures how well a
signal ranks pages once pages of different read length are put on an equal footing. The partial
correlation is 0.69 for output confidence, 0.58 for the logit-lens readout, 0.46 for the
overthinking signal, 0.45 for image-attention, and 0.39 for the DoLa margin. Output confidence
keeps the highest partial correlation.

\begin{table}[h]
\centering
\resizebox{0.55\columnwidth}{!}{%
\begin{tabular}{lrr}
\toprule
Method & SRCC & Partial \\
\midrule
Read length alone & 0.681 & -- \\
Output confidence & 0.775 & \textbf{0.693} \\
Image-attention & 0.733 & 0.446 \\
Logit-lens readout & 0.760 & 0.576 \\
DoLa margin & 0.436 & 0.395 \\
Overthinking & 0.591 & 0.463 \\
\bottomrule
\end{tabular}}
\caption{SRCC on the test images, and the partial Spearman correlation after removing the effect of
read length. Each signal is at its configuration in Table~\ref{tab:signals}. Bold marks the highest partial correlation.}
\label{tab:lengthctl}
\end{table}

\paragraph{Combination.} The equal-weight average of output confidence, image-attention, the
logit-lens readout and the DoLa margin reaches 0.857 [0.76, 0.89], the highest point estimate,
though its interval overlaps that of output confidence. Each signal is z-scored with
development-set statistics, and no weights are fitted. Adding the overthinking signal as a fifth
lowers the average to 0.817 [0.68, 0.88].

\subsection{Comparison with prompted rating}
\label{sec:comparison}

We compare output confidence with a prompted quality rating. The rating prompt is Q-Doc's
verbatim prompt~\cite{qdoc2025}, which asks for one of five quality words (bad, poor, fair, good,
excellent). We run it on the probed Qwen3-VL-4B itself, so the model is held fixed, and on the
frontier model GPT-5.4 (Table~\ref{tab:rating}). A five-word answer takes only five values, so many pages share the same
score (ties), which limits SRCC. To test whether ties explain the gap, we also score an expected
rating: the average of the five levels (1 to 5), each weighted by the probability the model gives
its word as the first output token, as in Q-Align~\cite{qalign2024}. We also score Q-Doc's
CoT prompt~\cite{wei2022cot} on Qwen3-VL-4B, and both prompts on
DeepSeek-VL2~\cite{deepseekvl2_2024}, the model behind Q-Doc's published results
(Table~\ref{tab:stale}), re-run against the re-grounded label. DeepSeek-VL2 is a mixture of
experts with 27B parameters in total and 4.5B activated per token.

\begin{table}[h]
\centering
\resizebox{\columnwidth}{!}{%
\begin{tabular}{llrr}
\toprule
Method & Model & SRCC [95\% CI] & PLCC \\
\midrule
Output confidence & Qwen3-VL-4B & \textbf{0.775 [0.62, 0.86]} & 0.772 \\
Prompted rating & Qwen3-VL-4B & 0.446 [0.36, 0.54] & 0.636 \\
Prompted rating + CoT & Qwen3-VL-4B & 0.485 [0.42, 0.55] & 0.607 \\
Expected rating & Qwen3-VL-4B & 0.399 [0.26, 0.55] & 0.693 \\
\midrule
Prompted rating & DeepSeek-VL2 & 0.629 [0.56, 0.67] & 0.682 \\
Prompted rating + CoT & DeepSeek-VL2 & 0.599 [0.54, 0.64] & 0.656 \\
\midrule
Prompted rating & GPT-5.4 & 0.734 [0.65, 0.79] & 0.706 \\
Prompted rating + CoT & GPT-5.4 & 0.657 [0.58, 0.71] & 0.671 \\
\bottomrule
\end{tabular}}
\caption{Output confidence vs.\ the Q-Doc prompted rating on the test images, against
the re-grounded label. Bold marks the highest SRCC.}
\label{tab:rating}
\end{table}

On the same model, output confidence reaches 0.775 [0.62, 0.86], against 0.446 [0.36, 0.54] for
the model's own rating, a gap of 0.33 in SRCC. One possible reason is ties. The rating takes only
five values, so many pages receive the same score, and a rank correlation cannot order pages that
tie. The expected rating removes the ties, because it is a weighted average of the five levels.
It reaches only 0.399 [0.26, 0.55], so ties do not explain why output confidence is higher. The
model's verbalized judgment of readability is a weaker signal than its confidence while reading,
even in a continuous form.

We also ask whether a stronger model or step-by-step reasoning closes the gap. The larger
DeepSeek-VL2 (27B parameters in total) rates better than Qwen3-VL-4B (0.629 [0.56, 0.67]), but its
point estimate stays below that of output confidence from the 4B model. Chain-of-thought does not
help consistently: it raises the rating by 0.04 on Qwen3-VL-4B and lowers it by 0.03 on
DeepSeek-VL2 and by 0.08 on GPT-5.4, with overlapping intervals. The frontier model GPT-5.4
rates better still (0.734 [0.65, 0.79]), and the intervals of its rating and of the 4B model's
output confidence overlap. No rating variant has a higher point estimate than output confidence (0.40 to 0.73 against
0.775).

\subsection{Generalization across models}
\label{sec:crossmodel}

Table~\ref{tab:crossmodel} repeats the protocol on five further open vision-language
models from four families, spanning 4B to 30B parameters: InternVL3.5-4B~\cite{internvl35_2025},
Gemma-4-E4B~\cite{gemma4_2026}, Qwen3.5-4B~\cite{qwen35_2026}, and Qwen3-VL~\cite{qwen3vl2025} (8B and a 30B
mixture-of-experts). Each model and signal uses its own configuration, selected as in \S\ref{sec:setup}.

\begin{table}[h]
\centering
\resizebox{\columnwidth}{!}{%
\begin{tabular}{lrrrrr}
\toprule
Model & \shortstack[r]{Output\\confidence} & \shortstack[r]{Image-\\attention} & \shortstack[r]{Logit-lens\\readout} & \shortstack[r]{DoLa\\margin} & \shortstack[r]{Overthinking\\signal} \\
\midrule
Qwen3-VL-4B (primary) & \textbf{0.775} & 0.733 & \underline{0.760} & 0.436 & 0.591 \\
InternVL3.5-4B & \underline{0.763} & \textbf{0.765} & 0.707 & 0.177 & 0.692 \\
Gemma-4-E4B & \underline{0.652} & 0.335 & 0.627 & 0.363 & \textbf{0.715} \\
Qwen3.5-4B & 0.793 & 0.796 & \underline{0.854} & \textbf{0.863} & 0.795 \\
Qwen3-VL-8B & \textbf{0.805} & 0.762 & \underline{0.766} & 0.540 & 0.502 \\
Qwen3-VL-30B-A3B & \textbf{0.710} & 0.195 & \underline{0.668} & 0.492 & 0.011 \\
\bottomrule
\end{tabular}}
\caption{SRCC on the test images for each signal on six open VLMs. Bold marks the best signal per
model and underline the second best. The logit-lens readout layer is selected per model, and the DoLa
margin uses the deepest stored layer.}
\label{tab:crossmodel}
\end{table}

\paragraph{Stability across models.} Output confidence is the most stable signal across models. We call a signal stable when its SRCC varies little across models. Output confidence has the narrowest range (0.65 to
0.81) and is the best, or within 0.03 of the best, single signal on four of
the six. Image-attention (0.20 to 0.80) and the DoLa margin (0.18 to 0.86) vary much more
between models. No signal wins everywhere. On Qwen3.5-4B every other signal matches or exceeds
output confidence, and on Gemma-4-E4B the overthinking signal does.

\subsection{Ablations}
\label{sec:ablations}

\paragraph{Generation budget.} Transcribing a whole page is expensive, so we ask how many tokens the probe must read. Rather than running inference again for each
$N$, we run each page once with greedy decoding, store the signals for the full transcription, and
simulate a smaller budget by keeping only the first $N$ tokens. Table~\ref{tab:budget} sweeps $N$ with each signal's aggregation and layer fixed.
Output confidence peaks at 128 tokens (0.775), is 0.55 to 0.62 for 16 to 64 tokens, and
falls to 0.37 over the full read. Image-attention changes little from 16 to 256 tokens (0.73 to 0.79) and is lower
over the full read (0.66). The logit-lens readout improves with length (0.43 to 0.76), which is consistent with
the read-length effect above, since longer reads are more often of readable pages. Output confidence and
image-attention need only the start of the transcription, while the logit-lens readout is best
over the full transcription.

\begin{table}[h]
\centering
\resizebox{\columnwidth}{!}{%
\begin{tabular}{lrrrrrr}
\toprule
Signal & $N{=}16$ & $N{=}32$ & $N{=}64$ & $N{=}128$ & $N{=}256$ & Full \\
\midrule
Output token prob. (p25) & 0.584 & 0.548 & 0.621 & \textbf{0.775} & 0.724 & 0.369 \\
Entropy (p75) & 0.587 & 0.546 & 0.622 & \textbf{0.776} & 0.724 & 0.355 \\
Image-attention (L33, mean) & 0.748 & \textbf{0.789} & 0.733 & 0.735 & 0.730 & 0.664 \\
Logit-lens readout (L9, mean) & 0.433 & 0.536 & 0.589 & 0.680 & 0.726 & \textbf{0.760} \\
\bottomrule
\end{tabular}}
\caption{SRCC on the 24 test documents when each signal is read from only the first
$N$ generated tokens, with its aggregation, layer and sign fixed at the Table~\ref{tab:signals} configuration (layer 33 for image-attention, layer 9 for the
logit-lens readout). Bold marks the best $N$ for each signal.}
\label{tab:budget}
\end{table}

\paragraph{Specificity to the reading task.} Does output confidence track readability
for any prompt, or only when the model reads the page? We re-ran the probe on the same
model, images and layers, varying only the prompt. The prompts are the first line only, the Q-Doc quality
rating, the document type, and a one-word gist (Table~\ref{tab:prompt-control}). For each
prompt, we select the configuration as in \S\ref{sec:setup}.

\begin{table}[h]
\centering
\resizebox{\columnwidth}{!}{%
\begin{tabular}{@{}l p{0.34\columnwidth} r rr@{}}
\toprule
Prompt & Instruction & Tokens & \shortstack[r]{Output\\confidence} & \shortstack[r]{Logit-lens\\readout} \\
\midrule
Transcription & ``Transcribe all the text in this image exactly as written, preserving reading order.'' & 313 & $\mathbf{0.775}$ & $\mathbf{0.760}$ \\
First line & ``Transcribe only the first line of text in this document, exactly as written.'' & 8 & $0.378$ & $0.399$ \\
Quality rating & Q-Doc rating prompt (answer one of excellent / good / fair / poor / bad) & 2 & $\underline{0.550}$ & $0.524$ \\
Document type & ``What type of document is this? Answer with a short noun phrase only.'' & 2 & $0.436$ & $0.516$ \\
One-word gist & ``Summarize this document in one word.'' & 2 & $0.436$ & $\underline{0.591}$ \\
\bottomrule
\end{tabular}}
\caption{Internal signals under five prompts, as SRCC on the test images. ``Tokens''
is the median generated length. The model, images and layers are fixed; only the prompt
changes. Bold marks the best prompt for each signal and underline the second best.}
\label{tab:prompt-control}
\end{table}

Output confidence is highest when the model transcribes the whole page (0.775), against
0.38 to 0.55 for the four short prompts. The logit-lens readout shows the same pattern (0.760
against 0.40 to 0.59). The first-line prompt also asks the model to read, yet it
scores lowest (0.38), below the quality-rating prompt (0.55). On the quality-rating prompt the
emitted token is the rating itself, so its confidence reads the model's confidence in a rating
word, not the page. Moving from the verbalized rating (0.45, Table~\ref{tab:rating}) to this
confidence (0.55) adds 0.10, and moving on to transcription (0.77) adds a further 0.23, so most
of the gap in \S\ref{sec:comparison} comes from the task.

\section{Discussion}

\paragraph{Output confidence without training.} A VLM trained to read has presumably learned how
decisively it can resolve each glyph. We expect the next-token distribution to be peaked when
the page is clear, and probability to spread over several candidates when blur or poor light
hides a character. Output confidence reads this directly. Its low-confidence tail over the
first 128 tokens gives the highest point estimate among the single signals, and the score is
lower over the full read (Table~\ref{tab:budget}). The signal costs nothing beyond the reading
pass, since the token probabilities are part of generation.

\paragraph{Layer-wise signals vs.\ output confidence.} The logit-lens readout and
the DoLa margin ask how strongly an intermediate layer predicts the emitted token.
On Qwen3-VL-4B the logit-lens readout reaches 0.76, but read length alone reaches 0.68, and removing it
lowers the logit-lens readout to 0.58, against 0.69 for output confidence. Across models the layer-wise signals also vary more (the DoLa
margin from 0.18 to 0.86) than output confidence (0.65 to 0.81).

\paragraph{Relation to trained predictors.} A trained document-quality regressor learns
a quality score from labeled data and reaches higher correlations on the label it was
trained on (\S\ref{sec:stale}). Our signal needs no labels at
inference and no extra model, since it reads the states a reading model already produces. It
needs labeled pages only to choose its configuration (6 development documents here). It suits
settings with little labeled data, and it does not replace a trained predictor where labeled
data and a training budget are available.

\section{Conclusion}

We treat document image quality, in the practical sense of readability, as the
reliability of a model's read rather than the appearance of the image, and judge it from
a vision-language model's own internal signals during a normal transcription pass, with
no quality head trained and no rating prompted. With a label re-grounded on three current readers, the model's output
confidence over the first 128 generated tokens ranks the test images with an SRCC of 0.77, above the same
model's prompted rating (0.45) and close to a frontier model's rating (0.73). The benchmark's
shipped OCR-accuracy label is stale, and other OCR-accuracy labels may need refreshing
as readers improve.

\paragraph{Limitations and future work.} We probe six open models on one
dataset of 30 documents, 24 of them for testing, so the intervals are wide. Extending the probe to a second document-quality dataset would show how far the
result generalizes. The label is the
median of three readers; it is robust to any single reader's failure, but it still
measures what current readers can recover, and it will age as they improve. Finally, the signal ranks pages but is not a
calibrated score; mapping it to an absolute readability threshold for deployment is left
to future work.

{
    \small
    \bibliographystyle{ieeenat_fullname}
    \bibliography{main}
}

\end{document}